\documentclass[journal,10pt,letterpaper]{IEEEtran}

\usepackage{cite}
\usepackage{amsmath,amssymb}
\usepackage{graphicx}
\usepackage{booktabs}
\usepackage[hidelinks]{hyperref}
\hypersetup{
  pdftitle={Template-Guided General-Purpose Agent for Closed-Loop TCAD Device Optimization},
  pdfauthor={Junjie Zhou; Chenhua Wang; Kang Wang; Menglin Huang; Shiyou Chen},
  pdfsubject={IEEE TCAD submission manuscript},
  pdfkeywords={TCAD, coding agents, device optimization, large language models, semiconductor devices}
}
\graphicspath{{figures/}}
\newcommand{\Ion}{I_{\mathrm{on}}}
\newcommand{\Ioff}{I_{\mathrm{off}}}
\newcommand{\Vg}{V_{\mathrm{g}}}
\newcommand{\Id}{I_{\mathrm{d}}}
\newcommand{\CR}{\mathrm{CR}}

\newcommand{\doi}[1]{\href{https://doi.org/#1}{\nolinkurl{#1}}}

\begin{document}

\title{Template-Guided General-Purpose Agent for Closed-Loop TCAD Device Optimization}
% Original authors and affiliation from EAC_tex/prb_en_template_revise.tex.
% Chenhua Wang and Kang Wang inserted as second and third authors by user request.
% That source comments out both email commands and designates no corresponding author.
% Contact addresses are retained here without inventing a corresponding-author role.
\author{Junjie Zhou, Chenhua Wang, Kang Wang, Menglin Huang, and Shiyou Chen%
\thanks{The authors are with the College of Integrated Circuits and Micro-Nano Electronics, and Key Laboratory of Computational Physical Sciences (MOE), Fudan University, Shanghai 200433, China (e-mail: menglinhuang@fudan.edu.cn; chensy@fudan.edu.cn).}}

\maketitle
\bstctlcite{IEEE:BSTcontrol}

\begin{abstract}
Conventional technology computer-aided design (TCAD) automation faces challenges arising from complex scripting syntax and demanding debugging requirements. Although existing TCAD agents have established an initial paradigm for natural-language-driven device optimization using large language models, their heavy reliance on domain-specific fine-tuning and fixed prompting workflows makes preliminary data preparation laborious. With the rapid development of harness-style coding agents, it has become increasingly feasible to use brief initial instructions to drive task decomposition, code editing, command execution, and iterative refinement. We present a template-driven general-purpose coding-agent paradigm as an alternative to the conventional route based on specialized fine-tuned models. Executable device templates provide structural priors, while the coding agent autonomously performs code editing, simulation execution, error recovery, and iterative parameter optimization based on physical feedback. Given only an initial prompt, a template, and optimization objectives, the proposed agent workflow completes closed-loop optimization without human intervention, successfully optimizing nanosheet and SiGe fin field-effect transistor devices. These results point to a shift in TCAD automation from fine-tuning specialized models and constructing fixed prompting workflows toward building closed-loop agent workflows based on templates, tool calls, and physical feedback.
\end{abstract}


\section{Introduction}
\IEEEPARstart{A}{s} advanced complementary metal--oxide--semiconductor (CMOS) technology nodes continue to scale, the coupling among device structures, material choices, doping profiles, and bias conditions becomes increasingly complex\cite{Mukesh2022GAA,Loubet2017StackedNanosheet,Bae2018MBCFET,Bhuwalka2025Nanosheet,Yang2022NanosheetDeformation}. Technology computer-aided design (TCAD) has become an indispensable simulation tool for device design and design--technology co-optimization (DTCO)\cite{SynopsysDTCO,Wang2018IntelDTCO,Ghasemzadeh2013FastTCAD,Kwon2021TCADChallenges,Liu2023CFETSRAM}. However, the scripting systems of Sentaurus Structure Editor (SDE) and Sentaurus Device (SDevice) require substantial domain expertise. Researchers must understand semiconductor physics and numerical convergence strategies, as well as specialized scripting syntax, mesh construction, physical-model selection, and electrical-characteristic extraction. Using large language models (LLMs) to reduce the engineering effort required for TCAD modeling and optimization has therefore become an active research direction in artificial-intelligence-assisted semiconductor design\cite{Pan2025LLMEDASurvey,He2023ChatEDA,Liu2023ChipNeMo}. In broader electronic design automation (EDA) code-generation tasks, related benchmarks and domain-specific models have also demonstrated the feasibility of LLM-assisted hardware design\cite{Thakur2024VeriGen,Liu2023VerilogEval,Lu2024RTLLM}.

Although LLMs have shown considerable potential for code generation and tool use in EDA, high-quality open-source engineering data are extremely scarce in TCAD. Training data are often restricted to a limited set of device families, fixed templates, and basic physical workflows. A model can therefore learn specific meshing and solution patterns, such as region definitions and contact naming, within the training distribution, yet encounter out-of-distribution (OOD) generalization problems once a target device departs from these structural priors\cite{SystematicOOD,MemorizeGeneralize}. In TCAD, the critical consequence of this mismatch extends beyond syntax errors: it is difficult to establish physical consistency between a natural-language description and the underlying device geometry, material regions, doping profiles, meshing strategy, and biasing sequence. For unusual geometries or exploratory three-dimensional structures, LLMs struggle to construct geometry and meshes reliably from text prompts alone. They can readily produce code hallucinations, including nonexecutable commands, region/contact mismatches, or scripts that appear syntactically reasonable but fail to implement a valid physical workflow\cite{TaskAbstention2026}.

Recent studies, including TcadGPT\cite{Wang2026TcadGPT} and AgenticTCAD\cite{Fan2026AgenticTCAD}, have begun to address this problem through domain-specific TCAD agents. In particular, frameworks such as AgenticTCAD construct specialized datasets to fine-tune code models and integrate code generation, simulation execution, and parameter optimization into a closed loop, advancing TCAD automation from one-shot generation to end-to-end optimization\cite{Nguyen2024TCADInputLLM,Zhang2025ChatTCAD,Fan2026AgenticTCAD}. However, approaches that rely heavily on domain-specific fine-tuning and generation from scratch primarily improve generation within the covered distribution of device structures; they have not fundamentally overcome the reliability boundary for OOD devices. Generating an entire TCAD project from scratch for new geometries or material combinations still lacks sufficient structural constraints and guarantees of physical consistency.

Meanwhile, harness-style coding agents, represented by Claude Code, Codex, and Hermes, have developed rapidly, demonstrating strong capabilities in task decomposition, code retrieval, incremental editing, error repair, and iterative execution\cite{Jimenez2023SWEBench,Yang2024SWEAgent}. These advances prompt a reassessment of the technical route to TCAD automation\cite{Jeong2026AgenticTCADCalibration}. For complex and varied device structures, is it still necessary to invest heavily in training a specialized model that attempts to generate code from scratch? A more promising paradigm is to introduce high-quality device templates as structural priors and allow a general-purpose coding agent to handle incremental code modification and script debugging. Furthermore, compared with the fixed LLM-calling scripts in AgenticTCAD that depend heavily on prompt engineering, mainstream agent architectures driven by brief natural-language instructions exhibit stronger generalization and broader applicability when handling open-ended and varied TCAD tasks.

Motivated by this idea, we use the open-source AgenticTCAD workflow as a reference to evaluate specialized fine-tuned models on SDE/SDevice generation tasks. We also construct a general-purpose agent workflow based on executable device templates. Given only a template, an initial prompt, and optimization objectives, the coding agent automatically edits scripts, runs simulations, parses results, and performs multiple rounds of parameter updates. This design shifts the focus of TCAD automation from fine-tuning specialized models and constructing fixed prompting workflows to building stable closed-loop optimization workflows using structural priors, tool execution, and physical feedback.

\section{Methods}

\subsection{Specialized Fine-Tuned Model Route Based on AgenticTCAD}
\label{sec:reference}
For the specialized fine-tuning route, we used Qwen2.5-Coder-7B-Instruct as the base model and followed the supervised fine-tuning paradigm of AgenticTCAD to train the model to generate SDE/SDevice scripts from natural-language or task descriptions\cite{Fan2026AgenticTCAD}. We first used Qwen3.6-35B-A3B to derive prompts from the 8000 scripts released in\cite{Fan2026AgenticTCAD}, which had been generated by sampling the parameter spaces of SDE/SDevice projects for 22 devices using Sentaurus Workbench. The resulting prompt--script pairs formed the training dataset. Fine-tuning was performed for five epochs on these 8000 samples with a batch size of four; the other parameters were the same as those in\cite{Fan2026AgenticTCAD}. Training took 8 h on four NVIDIA RTX 4090D graphics processing units, after which the model loss converged to approximately 0.0025, indicating that the model could fit TCAD script-generation patterns within the training distribution. Once the model could generate SDE/SDevice scripts for fixed device structures using the supplied prompt templates, we followed the AgenticTCAD automatic optimization workflow, selected DeepSeek V4 Pro as the LLM for parameter-space optimization decisions, and performed 50 automatic optimization iterations.

\subsection{Template-Driven Workflow Based on a General-Purpose Coding Agent}
\label{sec:agent}
This workflow directly used Claude Code as the coding agent and DeepSeek V4 Pro as the optimization decision model, starting from an executable Sentaurus template project, namely iteration zero of the first set of experiments. The basic steps were to read the current SDE/SDevice templates and identify tunable device parameters; generate a new parameter combination based on the previous simulation results; automatically modify the scripts and execute the simulation; extract $\Ion$, $\Ioff$, subthreshold swing, and the ON/OFF ratio from the output curves; and feed these performance metrics back to the decision model to generate the next candidate parameter set\cite{Jimenez2023SWEBench,Yang2024SWEAgent}. Claude Code version 2.1.150 and Synopsys Sentaurus W-2024.03-SP1 were used.

\begin{center}
\fbox{%
\begin{minipage}{0.92\columnwidth}
\footnotesize
\textbf{Box 1. Initial prompt for nanosheet device optimization.}

You are an expert in Sentaurus TCAD. Starting from the nanosheet simulation in \texttt{iter00}, adjust SDE or SDevice parameters only within the parameter space defined in \texttt{design\_space.json} to meet or exceed the following targets: a subthreshold swing of approximately 60 mV/dec, $\Ion>0.001~\mathrm{A}/\mu\mathrm{m}$, and $\Ioff<2\times10^{-8}~\mathrm{A}/\mu\mathrm{m}$. Here, $\Ion$ is the current at $\Vg=0.65~\mathrm{V}$ and $\Ioff$ is the current at $\Vg=0~\mathrm{V}$. Run 50 simulation iterations, reconsidering and optimizing the parameters after every iteration. Name the directories using the \texttt{iter00} convention. Use the specified execution environment and thread count. After completing the runs, summarize the four metrics by iteration in a comma-separated values file.
\end{minipage}%
}
\end{center}

To further test LLM-based optimization in a broader parameter space, we introduced a SiGe fin field-effect transistor (FinFET) as the second optimization task. Its parameter space included gate length, source/drain and extension lengths, fin width and height, oxide thickness, substrate dimensions, source/drain and channel doping, body doping, and Ge composition. The SiGe FinFET task imposed two hard constraints: $\Ion>1.0\times10^{-3}~\mathrm{A}/\mu\mathrm{m}$ at the ON-state gate voltage $\Vg=-0.70~\mathrm{V}$, and $\Ioff<1.0\times10^{-8}~\mathrm{A}/\mu\mathrm{m}$ at the OFF-state gate voltage $\Vg=0~\mathrm{V}$. Subject to these two requirements, the objective was to improve $\Ion/\Ioff$ as much as possible.

\section{Results}

\subsection{ON/OFF Current-Ratio Optimization of a Nanosheet Device}
\begin{figure}[t]
  \centering
  \includegraphics[width=0.8\columnwidth]{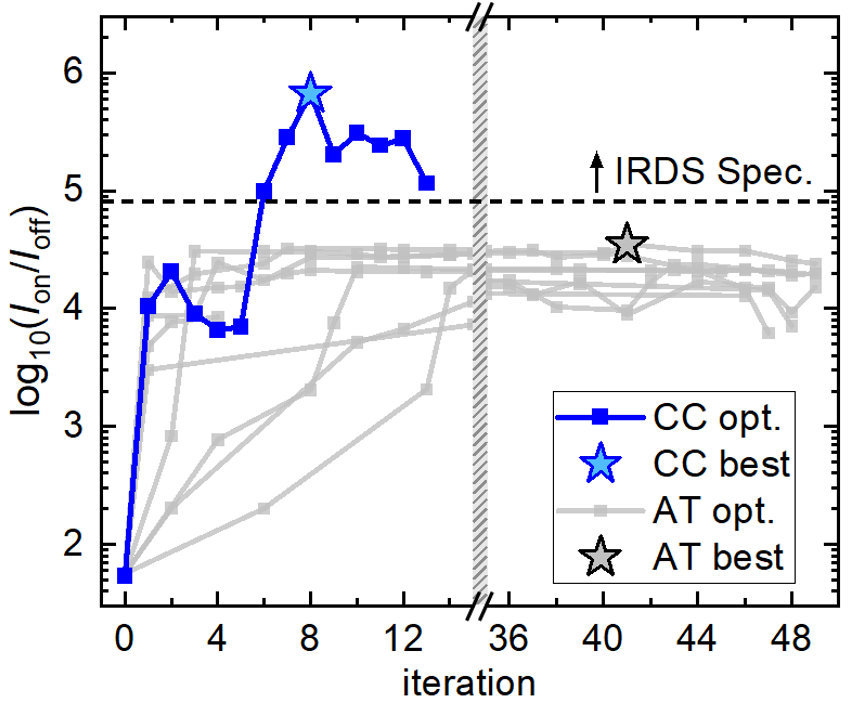}
  \caption{Optimization trajectories of the Claude Code template-driven workflow and the AgenticTCAD-style specialized route. The ordinate is $\log_{10}(\Ion/\Ioff)$, and the dashed line indicates the International Roadmap for Devices and Systems (IRDS) specification. The blue curve shows unattended optimization using Claude Code and DeepSeek V4 Pro, and the gray curves show the AgenticTCAD-style optimization trajectories. Stars mark the best designs.}
  \label{fig:optimization_trace}
\end{figure}

\begin{figure}[t]
  \centering
  \includegraphics[width=\columnwidth]{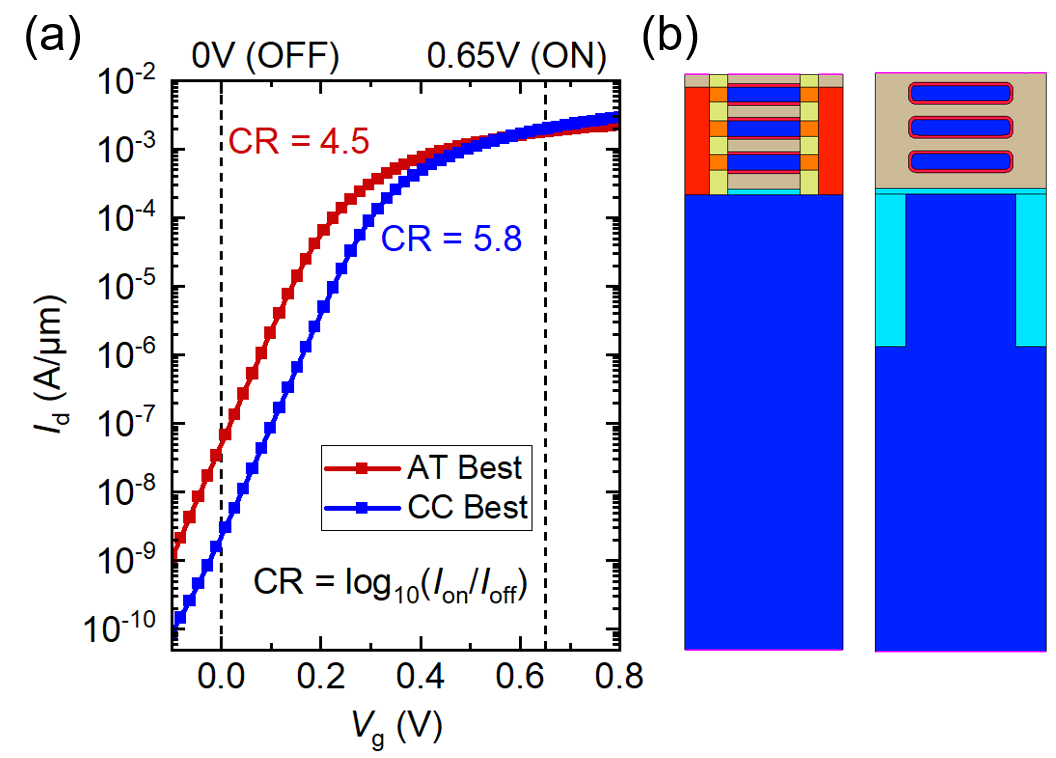}
  \caption{Electrical characteristics and structures of the two best designs. (a) $\Id$--$\Vg$ curves of the best Claude Code and AgenticTCAD designs. OFF-current and ON-current are extracted at $\Vg=0~\mathrm{V}$ and $0.65~\mathrm{V}$, respectively, with $\CR=\log_{10}(\Ion/\Ioff)$. (b) Corresponding device structures.}
  \label{fig:idvg_structure}
\end{figure}

We first attempted to reproduce the nanosheet device optimization in AgenticTCAD, aiming to improve $\Ion/\Ioff$ while maintaining a reasonable subthreshold swing. Table~\ref{tab:main_results} summarizes four performance metrics at different design points: subthreshold swing (SS), ON-current $\Ion$, OFF-current $\Ioff$, and the current-ratio metric (CR). AT best denotes the best result from our reproduction of the AgenticTCAD study, corresponding to the first route. CC best denotes the best result obtained using Claude Code, corresponding to the second route, and Ref. best denotes the best result reported in\cite{Fan2026AgenticTCAD}. In our reproduction, the initial AgenticTCAD design had a high $\Ion$, but $\Ioff$ reached $8.36\times10^{-5}~\mathrm{A}/\mu\mathrm{m}$ and CR was only 1.75, indicating substantial OFF-state leakage. In contrast, the best Claude Code design increased CR to 5.82 while maintaining a subthreshold swing of approximately $61.42~\mathrm{mV/dec}$. Fig.~\ref{fig:optimization_trace} compares the optimization trajectories of the Claude Code template-driven workflow and the AgenticTCAD-style specialized route. Fig.~\ref{fig:idvg_structure} further compares the transfer characteristics and device structures of their best designs.

\begin{table}[t]
  \caption{Performance Comparison of Key Design Points With IRDS Specifications. $\CR=\log_{10}(\Ion/\Ioff)$.}
  \label{tab:main_results}
  \centering
  \setlength{\tabcolsep}{2.0pt}
  \begin{tabular*}{\columnwidth}{@{\extracolsep{\fill}}lcccc@{}}
    \toprule
    Design point & \shortstack{SS\\(mV/dec)} & \shortstack{$\Ion$\\($\mathrm{A}/\mu\mathrm{m}$)} & \shortstack{$\Ioff$\\($\mathrm{A}/\mu\mathrm{m}$)} & CR\\
    \midrule
    Before opt. & 267.20 & $4.75\times10^{-3}$ & $8.36\times10^{-5}$ & 1.75\\
    AT best & 61.06 & $1.78\times10^{-3}$ & $5.04\times10^{-8}$ & 4.55\\
    CC best & 61.42 & $2.02\times10^{-3}$ & $3.03\times10^{-9}$ & 5.82\\
    Ref.\cite{Fan2026AgenticTCAD} best & 60.38 & $2.31\times10^{-3}$ & $8.26\times10^{-9}$ & 5.45\\
    IRDS spec. & 72.00 & $7.87\times10^{-4}$ & $1.00\times10^{-8}$ & 4.90\\
    \bottomrule
  \end{tabular*}
\end{table}

The optimization trajectories show that performance improvement was not simply a matter of maximizing $\Ion$, but involved a clear multiobjective tradeoff. The best result of the local AgenticTCAD-style specialized route occurred at \texttt{iter41} of the ninth run. Its subthreshold swing was $61.06~\mathrm{mV/dec}$, but $\Ioff$ remained at $5.04\times10^{-8}~\mathrm{A}/\mu\mathrm{m}$, failing to meet the IRDS OFF-current specification. The best Claude Code design mainly improved CR to 5.82 by further reducing $\Ioff$, thereby exceeding the IRDS specification. This indicates that the general-purpose agent workflow can conduct an interpretable tradeoff search among drive current, OFF-state leakage, and subthreshold swing, rather than simply perturbing parameters in a single direction.

To further explain the performance difference, Table~\ref{tab:param_compare} compares the key geometric and doping parameters of the best Claude Code and AgenticTCAD designs. The Claude Code design used a shorter gate length of $L_{\mathrm{g}}=0.024~\mu\mathrm{m}$, a larger nanosheet width of $\mathrm{NSwt}=0.032~\mu\mathrm{m}$, and higher source/drain doping of $6.0\times10^{21}~\mathrm{cm}^{-3}$. Meanwhile, substrate doping was reduced from $1.0\times10^{18}~\mathrm{cm}^{-3}$ in the best AgenticTCAD design to $8.0\times10^{16}~\mathrm{cm}^{-3}$. Together, these changes enhanced ON-state carrier injection and reduced OFF-state leakage, yielding the higher current ratio of the Claude Code design in Fig.~\ref{fig:idvg_structure}(a).

\begin{table}[t]
  \caption{Key Parameters of the Best Claude Code and AgenticTCAD Designs. Geometric Parameters Follow the Sentaurus Template Coordinate Convention in $\mu\mathrm{m}$; Doping Concentrations Are in $\mathrm{cm}^{-3}$.}
  \label{tab:param_compare}
  \centering
  \setlength{\tabcolsep}{2.5pt}
  \begin{tabular*}{\columnwidth}{@{\extracolsep{\fill}}lcc@{}}
    \toprule
    Parameter & CC best & AT best\\
    \midrule
    $L_{\mathrm{g}}$ ($\mu\mathrm{m}$) & 0.024 & 0.028\\
    $L_{\mathrm{ext}}$ ($\mu\mathrm{m}$) & 0.006 & 0.005\\
    $L_{\mathrm{sd}}$ ($\mu\mathrm{m}$) & 0.008 & 0.006\\
    $\mathrm{NSwt}$ ($\mu\mathrm{m}$) & 0.032 & 0.028\\
    $\mathrm{NSt}$ ($\mu\mathrm{m}$) & 0.005 & 0.0035\\
    $\mathrm{NSbuf}$ ($\mu\mathrm{m}$) & 0.004 & 0.0035\\
    $\mathrm{SD\_Doping}$ ($\mathrm{cm}^{-3}$) & $6.0\times10^{21}$ & $3.5\times10^{21}$\\
    $\mathrm{SDE\_Doping}$ ($\mathrm{cm}^{-3}$) & $3.0\times10^{20}$ & $1.5\times10^{20}$\\
    $\mathrm{Sub\_Doping}$ ($\mathrm{cm}^{-3}$) & $8.0\times10^{16}$ & $1.0\times10^{18}$\\
    \bottomrule
  \end{tabular*}
\end{table}

\subsection{Requirement-Constrained Optimization of a SiGe FinFET}
\begin{figure}[t]
  \centering
  \includegraphics[width=\columnwidth]{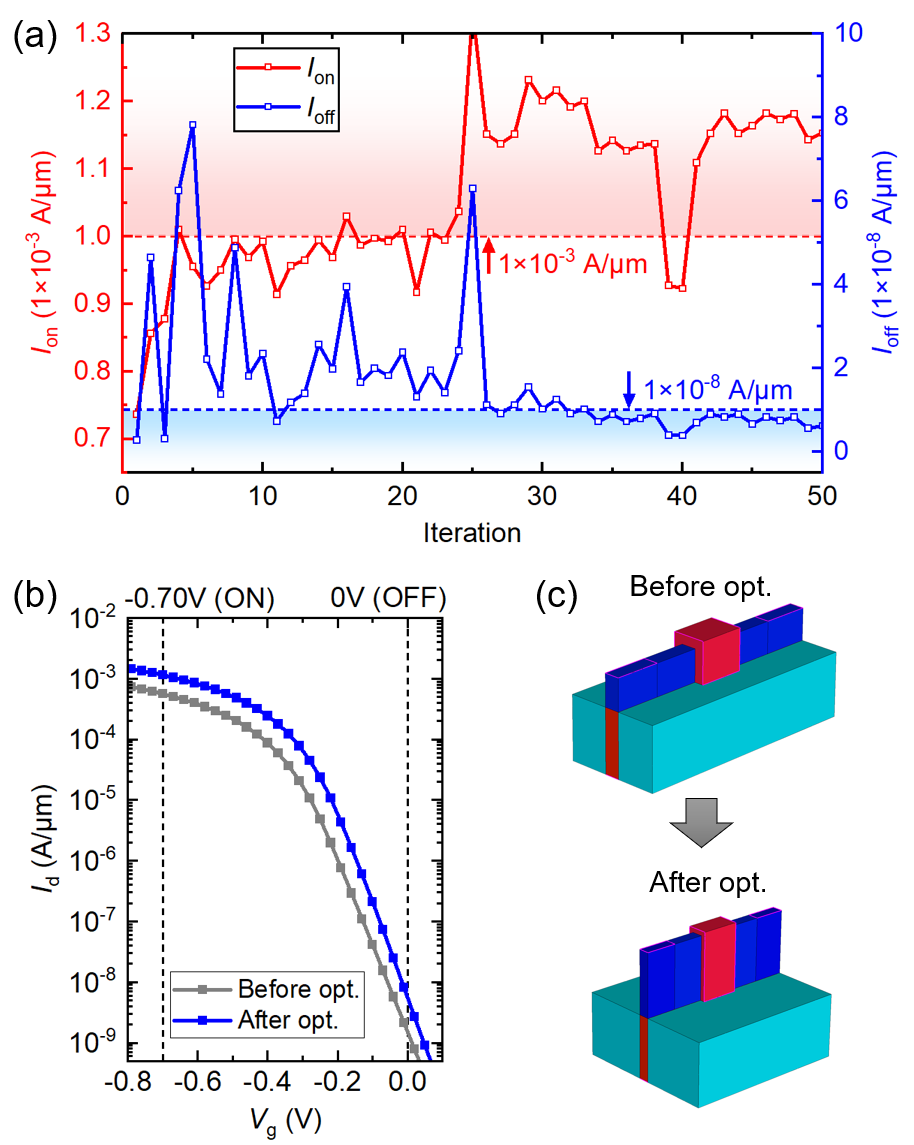}
  \caption{Claude Code optimization results for the SiGe FinFET template. The upper panel shows $\Ion$ and $\Ioff$ over 50 iterations. The red and blue dashed lines indicate the ON-current target of $1.0\times10^{-3}~\mathrm{A}/\mu\mathrm{m}$ and the OFF-current limit of $1.0\times10^{-8}~\mathrm{A}/\mu\mathrm{m}$, respectively. The lower panels compare the $\Id$--$\Vg$ curves and corresponding FinFET structures before and after optimization. ON-current and OFF-current are extracted at $\Vg=-0.70~\mathrm{V}$ and $0~\mathrm{V}$, respectively.}
  \label{fig:sige_finfet}
\end{figure}

To further examine whether the template-driven agent could handle explicit engineering requirements, we selected a SiGe FinFET with a broader tunable parameter space. The optimization covered not only device geometry and regional doping but also the Si--Ge composition. Fig.~\ref{fig:sige_finfet} shows the results of 50 template-driven optimization iterations. The initial design had $\Ion=7.37\times10^{-4}~\mathrm{A}/\mu\mathrm{m}$, below the target, although it already met the OFF-current constraint. After multiple rounds of parameter search, iteration 27 was the first to satisfy both hard constraints, with $\Ion=1.14\times10^{-3}~\mathrm{A}/\mu\mathrm{m}$ and $\Ioff=9.17\times10^{-9}~\mathrm{A}/\mu\mathrm{m}$. Of all 50 iterations, 17 candidate designs met the target constraints. Among these candidates, the highest $\Ion$ was $1.19\times10^{-3}~\mathrm{A}/\mu\mathrm{m}$ at iteration 32, and the lowest $\Ioff$ was $5.62\times10^{-9}~\mathrm{A}/\mu\mathrm{m}$ at iteration 49. Unlike the nanosheet current-ratio optimization, this task required the agent to satisfy the specified constraints on drive current and OFF-state leakage in addition to maximizing CR.

\section{Discussion}

For TCAD optimization tasks constrained by existing templates, a general-purpose coding agent combined with a reasoning model can complete closed-loop optimization with limited prompting and without human intervention, achieving competitive device performance. This suggests that the key capabilities of TCAD automation may not come entirely from the specialized code-generation model itself, but from the cooperation of three components: an executable initial template with a clear physical meaning; a coding agent capable of automatically executing, diagnosing, and repairing scripts; and a reasoning model that makes parameter decisions based on quantitative performance feedback.

\begin{figure}[t]
  \centering
  \includegraphics[width=\columnwidth]{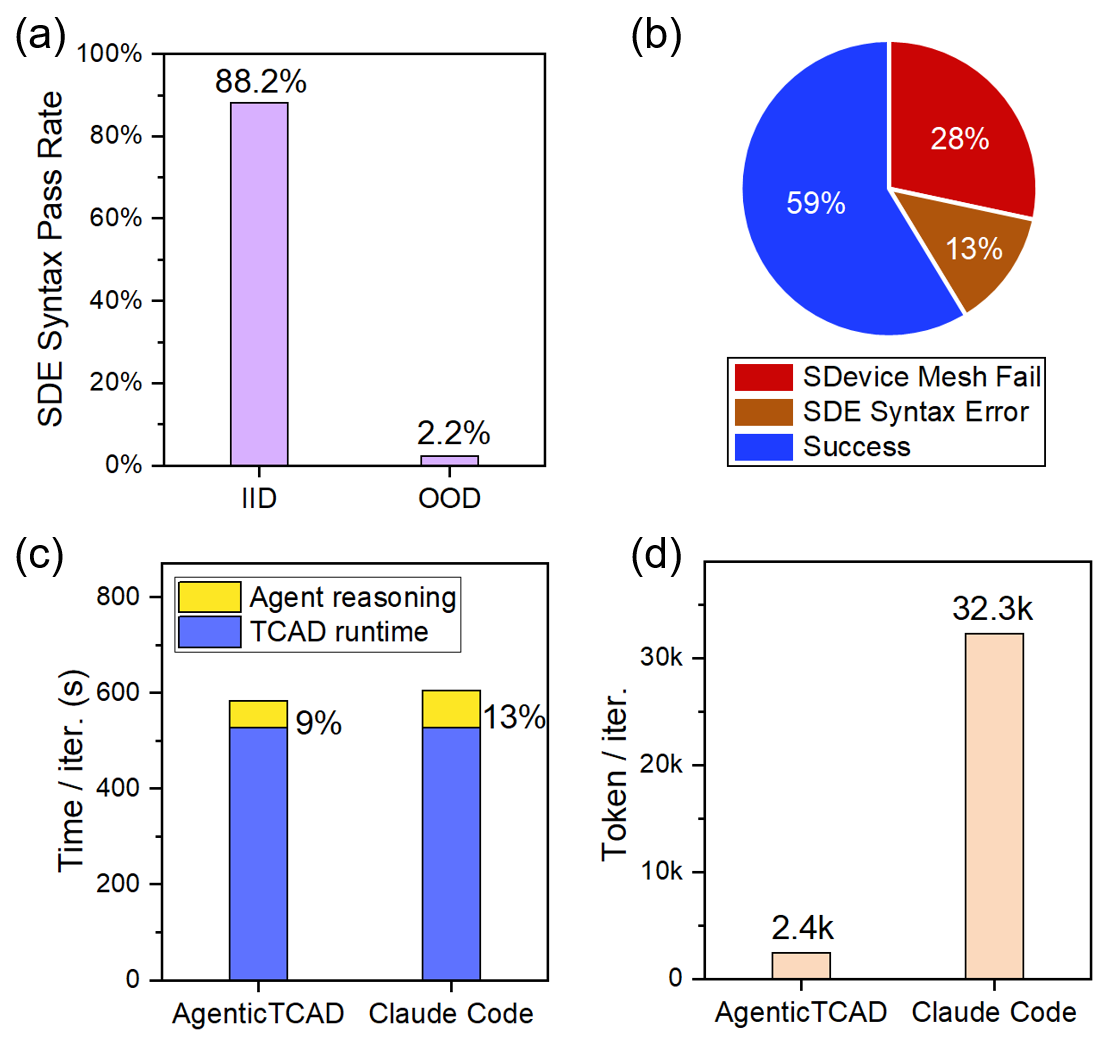}
  \caption{Code-generation reliability, execution status, and engineering overhead of TCAD agents. (a) SDE code-generation pass rates of the fine-tuned model on IID and OOD tasks. IID denotes code generation within the training-data space, whereas OOD denotes code generation for new device structures. (b) Execution status over ten AgenticTCAD runs with 50 iterations each, totaling 500 iterations. (c) Average per-iteration shares of agent reasoning time and TCAD runtime for AgenticTCAD and Claude Code. (d) Token use per iteration for the two workflows.}
  \label{fig:cost_compare}
\end{figure}

Consistently generating executable SDE/SDevice scripts is essential for TCAD automation. We evaluated the code-generation quality of the supervised fine-tuned Qwen2.5-Coder-7B-Instruct model on both independent and identically distributed (IID) and OOD tasks. The IID tasks used the 22 device structures included in the training set, with prompts requesting different parameter values. The OOD tasks used device structures absent from training, including memory devices, diodes, and photodetectors. As shown in Fig.~\ref{fig:cost_compare}(a), the fine-tuned model performed well on IID tasks: 88.2\% of the generated scripts passed the SDE syntax check. However, for new OOD device structures, even when detailed parameters and similar input formats were provided, the syntax pass rate dropped to only 2.2\%, and the structures generated by those passing scripts were also entirely incorrect. This indicates that the current fine-tuning strategy does not account for the multimodal mapping between device spatial structures and code, resulting in insufficient engineering generalization. Most OOD outputs mixed Scheme, Python, and Bash, indicating a high level of hallucination when the fine-tuned model was asked to generate scripts for new device types. Directly using an initial device template therefore avoids the complex and laborious fine-tuning process. Moreover, because each iteration copies and then modifies the structure from the preceding iteration, it also ensures stable structure generation.

However, script syntax was not the only issue encountered during AgenticTCAD execution. Fig.~\ref{fig:cost_compare}(b) summarizes the execution status of ten repeated runs with 50 iterations each, for a total of 500 iterations. Of these, 59\% completed successfully, 13\% encountered syntax errors at the SDE stage, and another 28\% successfully generated SDE structures but failed to converge during the subsequent SDevice solution because of poor mesh quality. Thus, the challenge of TCAD code generation extends beyond producing parsable scripts to generating structures and meshes that can be used reliably by the subsequent physical solver. Since SDE meshing depends on the definition of the physical structure, parameter changes during later optimization iterations often rescale several structural dimensions, causing the mesh to become poorly matched to the geometry. The specialized-model route that generates complete TCAD projects from scratch therefore faces engineering risks in geometry and numerical convergence as well as syntax reliability. In contrast, using device templates as structural priors and allowing general-purpose coding agents to make constrained modifications within template boundaries makes more direct use of the existing consistency among structures, contacts, meshes, and solution workflows.

In addition to reliability, engineering overhead determines the usability of an automated workflow. Fig.~\ref{fig:cost_compare}(c) compares the reasoning time and TCAD runtime per optimization iteration for the AgenticTCAD route and the Claude Code template-driven workflow. The average TCAD runtime was approximately 10 min per iteration. In both workflows, agent reasoning took substantially less time than the Sentaurus simulations, indicating that the main bottleneck was TCAD runtime rather than LLM inference. When simulation costs dominate, this leaves room to increase the reasoning budget of TCAD agents. Allowing more time for parameter analysis, failure diagnosis, and candidate comparison may improve optimization decisions more effectively than indiscriminately reducing agent reasoning. Potential approaches include discussion among multiple agents and more rigorous workflows with multiple rounds of reasoning.

Fig.~\ref{fig:cost_compare}(d) shows the difference in token use between the two routes. With fixed prompts and a scripted workflow, AgenticTCAD consumed substantially fewer tokens than Claude Code. Cache hits were not counted in the Claude Code measurements, so its raw context overhead would be even higher. Lower token use gives the AgenticTCAD-style workflow a cost advantage in batch execution, but may also limit the depth of context reading, error diagnosis, and candidate comparison within each iteration. This partly explains why AgenticTCAD-style optimization underperformed Claude Code in the nanosheet experiment: the latter traded higher token use for more extensive access to engineering context and greater reasoning capacity. The two routes therefore offer different tradeoffs among cost, reasoning depth, execution stability, and optimization quality, rather than a simple distinction between a superior and an inferior approach.

\section{Conclusion}

This article reassessed specialized fine-tuned models and template-driven general-purpose coding agents from the perspective of TCAD agent design. Supervised fine-tuning experiments based on Qwen2.5-Coder-7B-Instruct showed that a relatively small code model could learn SDE/SDevice script-generation patterns within the device structures covered by the training set. However, the gap between IID and OOD pass rates indicated that stable generalization to new device structures had not yet reached a practically usable level. Among 500 optimization iterations, 59\% completed successfully, 13\% encountered SDE syntax errors, and 28\% failed to converge in the subsequent SDevice calculation because of mesh quality. These results show that the central risks in TCAD automation concern not only code syntax but also consistency among device structures, meshes, and physical solution workflows.

Building on this analysis, we verified a template-driven unattended workflow based on Claude Code and DeepSeek V4 Pro. Given only an executable device template and optimization objectives, it automatically performed code modification, simulation execution, performance extraction, and parameter updates. It achieved a subthreshold swing of $61.42~\mathrm{mV/dec}$ and a maximum CR of 5.82 in the nanosheet task, and identified SiGe FinFET candidates satisfying $\Ion>1.0\times10^{-3}~\mathrm{A}/\mu\mathrm{m}$ and $\Ioff<1.0\times10^{-8}~\mathrm{A}/\mu\mathrm{m}$. Time and token analyses showed that an agent workflow with a single LLM call per iteration had lower token costs, but its smaller context and reasoning budgets could also limit the depth of optimization decisions. Overall, a more practical direction for current TCAD automation is to use reliable templates as structural priors and combine the engineering execution capabilities of general-purpose coding agents with the physical reasoning capabilities of LLMs, rather than relying entirely on specialized models to generate complete projects from scratch. This combination enables closed-loop device-parameter optimization systems that can execute simulations, receive feedback, and iterate.

\section*{Acknowledgment}
% Funding acknowledgment copied verbatim from EAC_tex/manuscript.tex.
This work was supported by National Key Research and Development Program of China (2024YFB4205002), National Natural Science Foundation of China (12334005, 12188101 and 12404089), Science and Technology Commission of Shanghai Municipality (24JD1400600), and Project of MOE Innovation Platform.

AI-use disclosure: Claude Code and DeepSeek V4 Pro assisted the TCAD workflow, and Qwen3.6-35B-A3B assisted prompt generation. OpenAI Codex assisted English translation and manuscript preparation.

% Balance the final reference page; recheck after changes affecting pagination.
\IEEEtriggeratref{21}
\bibliographystyle{IEEEtran}
\bibliography{references}

\end{document}